# Does the Validation Protocol Change the Verdict? Spatial and Temporal Transferability of Machine-Learning Air-Quality Models Across Beijing's Monitoring Network

YUSEN HUANG[*], The Chinese University of Hong Kong, Shenzhen, China
ANDI DOU, Metaseq AI, Shenzhen, China
HAN HUANG, Kingston University, Kingston upon Thames, UK
SHAOXU ZHENG, Southern University of Science and Technology, Shenzhen, China

How much does the choice of validation protocol change estimated performance in urban air-quality modelling? We compared LightGBM and ridge regression on four years of hourly data from 12 Beijing stations. With meteorological and calendar predictors alone, LightGBM achieved a $PM_{2.5}$ RMSE of 33.2 $\mu g\ m^{-3}$ under random five-fold validation and 34.2 under leave-one-station-out validation. Holding out time blocks raised RMSE to 61.3, close to ridge regression at 62.6. This pattern is consistent with shared pollution episodes influencing validation scores, although temporal shifts and training-set differences may also contribute. With concurrent observations from other stations, LightGBM improved on inverse-distance weighting at held-out sites by 3.8% for $PM_{2.5}$ and 3.2% for $NO_2$. For $O_3$, the ordering reversed when 16 hours with extreme readings were excluded from evaluation. Across the 12 sites, station-level $R^2$ decreased with nearest-neighbour distance (Spearman $\rho$ from −0.83 to −0.56). These results support matching validation to the intended prediction task and reporting simple interpolation baselines when concurrent monitoring data are available.

## 1 Introduction

Dense, reliable information on air pollution is a basic input to smart-city management: it supports exposure assessment, traffic and construction controls, health advisories, and the siting of new sensors. Because regulatory monitors are sparse—the Beijing dataset used here covers just 12 stations—a large literature has developed statistical and machine-learning (ML) models that fill the gaps in space and time. Land-use regression and interpolation were the traditional tools [1, 2]; over the past decade they have been joined by random forests, gradient boosting, and neural networks trained on monitor data together with meteorology, satellite retrievals, land use, traffic, and points of interest [3–6]. Cross-validated $R^2$ values of 0.8–0.9 are now routinely reported for daily $PM_{2.5}$ at 1-km resolution [4, 5].

The question we address is whether such numbers describe the task the models are used for. A model that is deployed to estimate concentrations at an unmonitored location, or to project them into a year it has not seen, is being asked to extrapolate in space or time. Random k-fold

Authors’ addresses: Yusen Huang, The Chinese University of Hong Kong, Shenzhen, 2001 Longxiang Boulevard, Shenzhen 518172, China; yusenhuang@link.cuhk.edu.cn. Andi Dou, Metaseq AI, Shenzhen, China; douandi@foxmail.com. Han Huang, Kingston University, Penrhyn Road, Kingston upon Thames KT1 2EE, UK; K2535921@kingston.ac.uk. Shaoxu Zheng, Southern University of Science and Technology, 1088 Xueyuan Avenue, Nanshan District, Shenzhen, Guangdong 518055, China; 12231108@mail.sustech.edu.cn.

[*] Correspondence: yusenhuang@link.cuhk.edu.cn

cross-validation (CV) does not test this: training and test observations are drawn from the same stations and the same hours, and anything the model learns about a particular station or a particular pollution episode is rewarded rather than penalized. The ecological and geoscientific literature has shown that this can inflate apparent skill dramatically when data are clustered in space [7–9], and the broader ML-for-science community has documented the same failure mode under the heading of data leakage [10]. Bergmeir and Benítez [11] recommended blocked CV for time-series evaluation.

For air quality specifically, the issue has two faces that are usually treated separately. The spatial face is familiar: can a model trained at some stations predict a new station? Leave-one-station-out (LOSO) CV is the natural test and is sometimes reported [3, 6]. The temporal face is less often discussed in the spatial-modeling literature but matters just as much: hourly concentrations at nearby stations are highly correlated, and the meteorological fields used as predictors are frequently shared among stations. Under random or LOSO CV the training set therefore contains, for many test hours, the concentrations observed at the other stations *at that same hour*, together with near-identical predictors. A flexible learner may capture episode-specific patterns that do not transfer to other periods. We refer to this risk as concurrent-episode leakage. Holding out complete time blocks tests transfer across periods. A simultaneous station and time holdout also tests transfer to new sites.

This study uses the open Beijing Multi-Site Air-Quality dataset [12, 13]—four complete years of hourly $PM_{2.5}$, $NO_2$, and $O_3$ at all 12 national stations with matched meteorology—to measure how the verdict on ML air-quality models depends on the validation protocol. We ask three questions:

- How large is the gap between random-CV skill and skill under temporal, spatial, and spatiotemporal block CV, for a nonlinear learner (LightGBM) and a linear benchmark (ridge regression)?
- When concurrent observations from the rest of the network are available as predictors, how much do ML models add over classical inverse-distance weighting (IDW) at a held-out station?
- How does transfer error depend on station characteristics, in particular distance to the nearest training station, and which pollutants are most affected?

The dataset is small by the standards of national-scale mapping studies, and offers a controlled comparison across 12 stations with different settings and degrees of isolation.

# 2 Materials and Methods

## 2.1 Data

We use the Beijing Multi-Site Air-Quality dataset from the UCI Machine Learning Repository [13], described in [12]. It contains hourly concentrations of six pollutants at 12 nationally monitored sites in Beijing (station codes 1001A–1012A) from 1 March 2013 to 28 February 2017 (35,064 h, 420,768 station-hours), together with hourly temperature, pressure, dew point, precipitation, wind direction, and wind speed from the nearest meteorological station. Site coordinates agree with Table 3 of Guo et al. [14] to within $0.001^\circ$. We used an equirectangular approximation to calculate distances. We analyze $PM_{2.5}$, $NO_2$, and $O_3$, which represent a regional secondary/primary mixture, a local traffic-dominated primary pollutant, and a photochemical secondary pollutant, respectively. Missing values are rare (1.1–2.7% for $PM_{2.5}$, 1.9–4.7% for $NO_2$, 1.4–6.0% for $O_3$, $\leq$1.4% for all meteorological variables); hours with a missing target were dropped for that pollutant and missing predictors were handled natively by LightGBM and by median imputation for ridge regression.

Figure 1 shows the station layout and the network-mean monthly time series. Seven stations lie within about 15 km of Tiananmen Square and are 4–7 km from their nearest neighbor; Gucheng (west), Changping and Dingling (northwest), and Shunyi and Huairou (northeast) are approximately 11–29 km from the nearest other station (Table 1). Mean $PM_{2.5}$ over the period ranged from 66 $\mu g\ m^{-3}$ at Dingling to 86 $\mu g\ m^{-3}$ at Dongsi, and mean $NO_2$ from 28 $\mu g\ m^{-3}$ at Dingling to 65 $\mu g\ m^{-3}$ at Wanliu. All three pollutants varied by season. Mean $PM_{2.5}$ fell over the first three annual blocks and rose in the fourth. The study period overlapped the 2013–2017 Clean Air Action Plan [15].

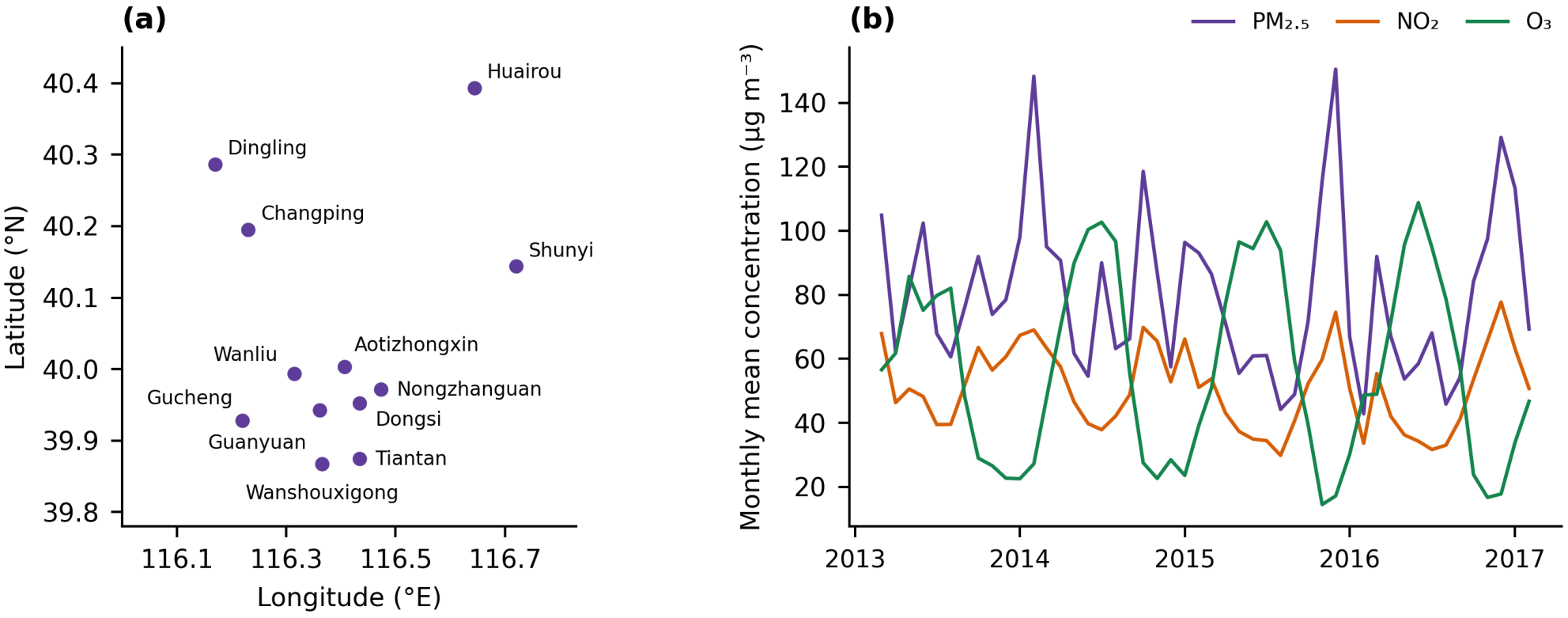

Fig. 1. (a) Location of the 12 national air-quality monitoring stations in Beijing; (b) network-mean monthly concentrations of $PM_{2.5}$, $NO_2$, and $O_3$, March 2013–February 2017.

Table 1. Station characteristics, March 2013–February 2017.

| Station | Setting | Nearest station (km) | Mean $PM_{2.5}$ | Mean $NO_2$ | Mean $O_3$ | Missing $PM_{2.5}/NO_2/O_3$ (%) |
|---|---|---|---|---|---|---|
| Aotizhongxin | Urban | 6.1 | 82.8 | 59.3 | 56.4 | 2.6/2.9/4.9 |
| Changping | Suburban (NW) | 11.4 | 71.1 | 44.2 | 57.9 | 2.2/1.9/1.7 |
| Dingling | Background | 11.4 | 66.0 | 27.6 | 68.5 | 2.2/3.5/3.5 |
| Dongsi | Urban | 4.0 | 86.2 | 53.7 | 57.2 | 2.1/4.6/1.9 |
| Guanyuan | Urban | 6.3 | 82.9 | 57.9 | 55.8 | 1.8/1.9/3.3 |
| Gucheng | Urban | 10.9 | 83.9 | 55.9 | 57.7 | 1.8/1.9/2.1 |
| Huairou | Suburban (NE) | 28.5 | 69.6 | 32.5 | 59.8 | 2.7/4.7/3.3 |
| Nongzhanguan | Urban | 4.0 | 84.8 | 58.1 | 58.5 | 1.8/2.0/1.4 |
| Shunyi | Suburban (E) | 28.4 | 79.5 | 43.9 | 55.2 | 2.6/3.9/4.2 |
| Tiantan | Urban | 5.9 | 82.2 | 53.2 | 56.0 | 1.9/2.1/2.4 |
| Wanliu | Urban | 6.9 | 83.4 | 65.3 | 48.9 | 1.1/3.1/6.0 |
| Wanshouxigong | Urban | 5.9 | 85.0 | 55.5 | 56.2 | 2.0/2.2/3.1 |

Mean concentrations in $\mu g\ m^{-3}$ over the whole period. Settings are descriptive labels used here. We treat Dingling as a regional background site.

## 2.2 Predictor Scenarios

Two predictor sets represent two deployment settings.

**S1, meteorology and calendar only.** Temperature, pressure, dew point, hourly precipitation, wind speed, wind direction (sine and cosine of the 16-point compass bearing, and the derived $u$ and $v$ components), hour of day and day of year (sine and cosine), day of week, month, and a heating-season indicator (15 November–15 March). This is the setting of meteorological-normalization and virtual-sensor studies in which no concurrent pollution observation is available at prediction time [16, 17]. S1 includes no station identifier or coordinates. We use “meteorology only” as shorthand for weather and calendar predictors.

**S2, S1 plus concurrent network observations.** Five features derived from the other stations’ concentrations at the same hour: the inverse-distance-weighted (IDW, power 2) mean [2], the unweighted network mean and standard deviation, the value at the nearest station with a valid reading, and the distance to that station. This is the setting of real-time spatial inference, in which a model fuses the live network with local covariates [3, 6].

In S2 the target station is never part of its own network features. When a station is held out as a test station, it is also removed from the network for *every* other station in the training set, so that no training feature uses an observation from the held-out station. This detail matters: including the held-out station in the training network features leaks its concentrations into the model indirectly. For random S2 CV, all held-out target labels were masked when constructing training-row network features; prediction retained concurrent observations from the other stations.

In random S2 validation, another station at the same hour may also belong to the test fold. Its reading is available when predicting the focal station. This design evaluates one missing target at a time with other monitors reporting. It does not simulate simultaneous outages at all masked stations.

## 2.3 Models

We compare a nonlinear and a linear learner, together with two interpolation baselines that use the S2 network features directly:

- **LightGBM** gradient-boosted regression trees [18]: 500 trees, learning rate 0.05, 63 leaves, minimum 50 samples per leaf, 80% row and column subsampling, $L_2$ regularization 1.0. Hyperparameters were fixed a priori at values typical of the applied literature and not tuned, so that no tuning leakage enters the comparison.
- **Ridge regression** ($\alpha = 1$) on standardized, median-imputed predictors.
- **IDW**: the power-2 inverse-distance-weighted mean of concurrent observations at the other stations.
- **Nearest station**: the concurrent value at the nearest station with a valid reading.

Models were fitted separately for each pollutant, scenario, and CV fold. Performance is summarized by root-mean-square error (RMSE), mean absolute error (MAE), mean bias, and the coefficient of determination $R^2$ computed within each fold; pooled RMSE across folds is the observation-weighted root mean of fold-level mean squared errors.

## 2.4 Validation Protocols

Four protocols were applied to identical data and models (Table 2). Each defines a different population about which the resulting error is a statement. The four temporal blocks covered 1 March 2013–28 February 2014, 1 March 2014–28 February 2015, 1 March 2015–28 February 2016, and 29 February 2016–28 February 2017. The first three blocks each contained 365 days, and the final block contained 366 days.

Table 2. Cross-validation protocols. In spatial and spatiotemporal folds, held-out stations are excluded from S2 features throughout. Random S2 masking is described in Section 2.2.

| Protocol | Folds | Held out in each fold | What the error estimates |
| --- | --- | --- | --- |
| Random | 5 | A random 20% of station-hours | Gap filling at monitored sites within the study period |
| Temporal | 4 | One approximately annual time block (dates in Section 2.4) | Transfer to a held-out year at monitored stations |
| Spatial (LOSO) | 12 | One station, all hours | Prediction at a new location, concurrent with training data |
| Spatiotemporal | 12 | Four stations × one approximately annual time block | Prediction at a new location in an unseen year |

For the spatiotemporal protocol the 12 stations were randomly partitioned once into three groups of four; each group was crossed with each of the four year-blocks, and the model was trained on the remaining eight stations in the remaining three years. Because this protocol also shrinks the training set (to 50% of the data) and the network available for S2 features (to 8 stations), its errors are not directly comparable to LOSO in size; we therefore report IDW under the same folds as a reference that is unaffected by training-set size. The analysis includes 396 learned-model fits and 198 baseline evaluations. The year-block design can train on observations later than the test block and does not assess forward forecasting.

# 3 Results

## 3.1 The Protocol Changes the Verdict for Meteorology-Only Models

Figure 2 and Table 3 summarize pooled RMSE by protocol. For the meteorology-only scenario S1, the dependence on protocol is striking. Under random CV, LightGBM achieved a $PM_{2.5}$ RMSE of 33.2 $\mu g\ m^{-3}$ ($R^2 = 0.83$), roughly half the error of ridge regression (61.9 $\mu g\ m^{-3}$, $R^2 = 0.41$). Under LOSO the picture was almost unchanged (34.2 $\mu g\ m^{-3}$). But when whole years were held out, LightGBM’s $PM_{2.5}$ RMSE rose to 61.3 $\mu g\ m^{-3}$ ($R^2 = 0.42$) and under spatiotemporal blocking to 61.3 $\mu g\ m^{-3}$—within 2.2% of the ridge model, whose error was essentially protocol-invariant (61.9–62.7 $\mu g\ m^{-3}$). The narrowing of the gap is consistent with a benefit from shared episodes. The design cannot separate episode overlap from year-to-year shifts or changes in training-set size.

The same pattern held, with smaller amplitude, for the other pollutants. For $NO_2$, LightGBM’s S1 RMSE was 20.1 $\mu g\ m^{-3}$ under random CV, 21.4 under LOSO, 26.4 under temporal, and 27.0 $\mu g\ m^{-3}$ under spatiotemporal blocking ($R^2$ from 0.67 to 0.40). For $O_3$ the values were 22.4, 23.3, 30.1, and 30.5 $\mu g\ m^{-3}$ ($R^2$ from 0.84 to 0.70). Ozone retained the most skill under strict blocking, consistent with its tight, largely instantaneous dependence on temperature, radiation (proxied by hour and season), and wind, whereas $PM_{2.5}$ accumulates over multi-day stagnation episodes whose timing is not recoverable from same-hour meteorology.

For transfer to unseen periods, LOSO was nearly as optimistic as random CV for S1. In LOSO, the training set still contains concurrent measurements from other stations at most test hours, and several of those stations share the same meteorological record as the held-out station (the dataset assigns each air-quality station to its nearest weather station, so Dongsi, Tiantan, and Nongzhanguan carry nearly identical meteorological records, as do Aotizhongxin and Guanyuan, and Changping and Dingling). For example, the six recorded weather fields at Dongsi and Tiantan matched at all 35,064 hours, counting common missing entries as matches. This overlap could help a flexible learner recognise a shared episode. LOSO tests spatial transfer during the observed period. Relative to random CV, temporal and spatiotemporal blocking raised LightGBM's S1 RMSE by 85% for $PM_{2.5}$, by 32–34% for $NO_2$, and by 34–36% for $O_3$, whereas LOSO raised it by only 3–7%.

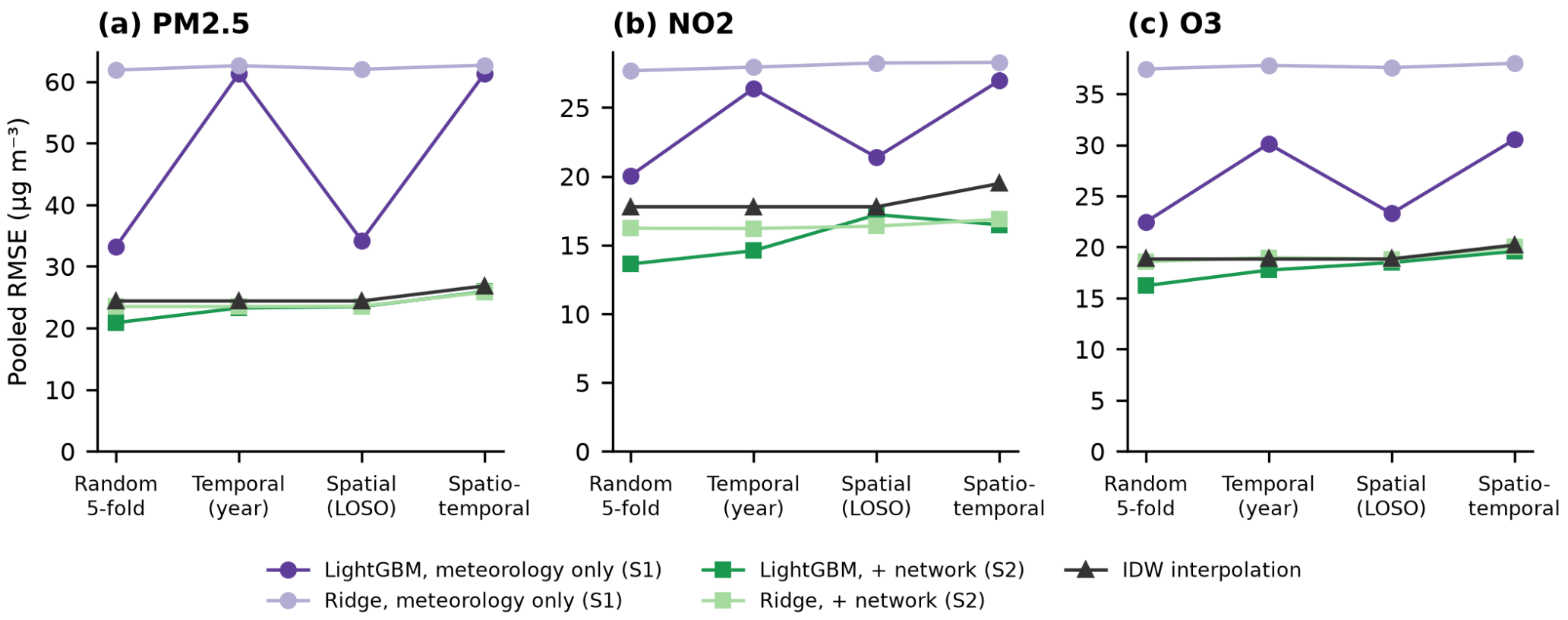

Fig. 2. Pooled RMSE of LightGBM and ridge regression under the two predictor scenarios, and of IDW interpolation, for (a) $PM_{2.5}$, (b) $NO_2$, and (c) $O_3$, as a function of validation protocol. S1 = meteorology and calendar predictors only; S2 = S1 plus concurrent observations from the rest of the network. Note the different vertical scales.

## 3.2 With Network Predictors, Machine Learning Adds Little over Interpolation

Adding concurrent network observations (S2) changed the problem fundamentally: the task became spatial interpolation of a strongly correlated field, with performance varying by site. LightGBM's LOSO RMSE fell to 23.5 μg $m^{-3}$ for $PM_{2.5}$ ($R^2 = 0.91$), 17.2 for $NO_2$ (0.69), and 18.5 μg $m^{-3}$ for $O_3$ (0.89), and the protocol dependence was much weaker (spatiotemporal RMSE 25.9, 16.5, and 19.6 μg $m^{-3}$). But the comparison that matters for a practitioner is against the simple baseline. Power-2 IDW, which involves no training at all, achieved LOSO RMSEs of 24.4, 17.8, and 18.8 μg $m^{-3}$; LightGBM improved on it by 3.8%, 3.2%, and 1.8%, respectively. Ridge regression on the same S2 features was as good as or better than LightGBM at held-out stations for $NO_2$ (16.4 vs. 17.2 μg $m^{-3}$) and within 0.4 μg $m^{-3}$ for the other pollutants.

Pooling conceals differences across sites. To compare methods on the same observations, we restricted scoring to station-hours with both a LightGBM S2 prediction and a valid IDW estimate. This excluded 10, 14 and 11 observations for $PM_{2.5}$, $NO_2$ and $O_3$, respectively. The pooled improvements rounded to the same percentages as above, but LightGBM had lower RMSE at only 6, 5 and 6 of the 12 sites, respectively.

An exploratory check showed that the $O_3$ comparison was sensitive to a few hours. Dongsi recorded 16 hourly values above 1,000 μg $m^{-3}$. We retained them in the primary analysis. We then excluded those hours across the network from scoring, holding the fitted models and predictions fixed. On the remaining 407,291 common station-hours, LightGBM S2 and IDW had RMSEs of 17.27 and 17.09 μg $m^{-3}$, respectively, compared with 18.48 and 18.83 on all 407,480 common observations. This reversal limits any claim of an $O_3$ advantage. This check cannot establish measurement error or determine how refitting LightGBM would affect the result.

We also refitted ridge regression in all 12 spatial folds under two alternative treatments of the extreme $O_3$ readings. Excluding just those 16 measurements from the targets and all network predictors gave RMSEs of 17.099 and 17.097 $\mu g\ m^{-3}$ for ridge and IDW on common observations. Removing the corresponding hours throughout the network gave 17.093 and 17.091 $\mu g\ m^{-3}$. The two methods thus remained close under both treatments. The LightGBM comparison above uses the original fits throughout.

The random-CV numbers for S2 would have told a different story. LightGBM’s random-CV RMSE was 20.9 $\mu g\ m^{-3}$ for $PM_{2.5}$ and 13.6 $\mu g\ m^{-3}$ for $NO_2$—14% and 23% better than IDW—consistent with the possibility that the model learned each station’s systematic offset from its neighbors from that station’s own training rows. At a genuinely new station no such offset is available. For $NO_2$, the pollutant with the strongest local (traffic) component, the reduction in relative gain was largest: the relative improvement over IDW under random CV was about seven times that under LOSO.

Table 3. Pooled RMSE ($\mu g\ m^{-3}$) and mean fold $R^2$ by pollutant, predictor scenario, model, and validation protocol. IDW and nearest-station baselines use network observations only (S2) and involve no training.

| Pollutant | Scenario | Model | Random | Temporal | Spatial (LOSO) | Spatiotemporal |
|---|---|---|---|---|---|---|
| $PM_{2.5}$ | S1 | LightGBM | 33.2 (0.83) | 61.3 (0.42) | 34.2 (0.82) | 61.3 (0.42) |
| | | Ridge | 61.9 (0.41) | 62.6 (0.40) | 62.0 (0.41) | 62.7 (0.40) |
| | S2 | LightGBM | 20.9 (0.93) | 23.3 (0.92) | 23.5 (0.91) | 25.9 (0.90) |
| | | Ridge | 23.5 (0.92) | 23.5 (0.91) | 23.6 (0.91) | 25.8 (0.90) |
| | | IDW | 24.4 (0.91) | 24.4 (0.91) | 24.4 (0.90) | 26.8 (0.89) |
| | | Nearest | 27.7 (0.88) | 27.7 (0.88) | 27.7 (0.88) | 31.1 (0.85) |
| $NO_2$ | S1 | LightGBM | 20.1 (0.67) | 26.4 (0.43) | 21.4 (0.55) | 27.0 (0.40) |
| | | Ridge | 27.7 (0.38) | 27.9 (0.36) | 28.2 (0.24) | 28.3 (0.33) |
| | S2 | LightGBM | 13.6 (0.85) | 14.6 (0.83) | 17.2 (0.69) | 16.5 (0.77) |
| | | Ridge | 16.2 (0.79) | 16.2 (0.78) | 16.4 (0.73) | 16.9 (0.76) |
| | | IDW | 17.8 (0.74) | 17.8 (0.74) | 17.8 (0.66) | 19.5 (0.68) |
| | | Nearest | 20.6 (0.66) | 20.6 (0.65) | 20.6 (0.56) | 25.2 (0.46) |
| $O_3$ | S1 | LightGBM | 22.4 (0.84) | 30.1 (0.71) | 23.3 (0.83) | 30.5 (0.70) |
| | | Ridge | 37.4 (0.56) | 37.8 (0.55) | 37.6 (0.56) | 38.0 (0.54) |
| | S2 | LightGBM | 16.2 (0.92) | 17.7 (0.90) | 18.5 (0.89) | 19.6 (0.88) |
| | | Ridge | 18.6 (0.89) | 19.0 (0.89) | 18.8 (0.89) | 20.0 (0.87) |
| | | IDW | 18.8 (0.89) | 18.8 (0.89) | 18.8 (0.89) | 20.2 (0.87) |
| | | Nearest | 24.0 (0.82) | 24.0 (0.81) | 24.0 (0.82) | 25.4 (0.79) |

Cells give pooled RMSE with the unweighted mean of fold $R^2$ in parentheses. The spatiotemporal design uses about half the station-hours for training and eight stations for the S2 network.

## 3.3 Station-Level Skill and Distance to the Nearest Monitor

Figure 3 plots LOSO $R^2$ for each held-out station against its distance to the nearest other station. The relationship was strongly negative for every pollutant and scenario (Spearman $\rho$ from −0.56 for $O_3$ in S2 to −0.83 for $NO_2$ in S2). The seven core stations, 4–7 km from a neighbor, were predicted with $R^2$ of 0.82–0.86 ($PM_{2.5}$, S1) and 0.93–0.96 ($PM_{2.5}$, S2); the two stations 28 km from a neighbor, Shunyi and Huairou, reached only 0.73–0.79 and 0.84–0.85. $NO_2$ had the lowest mean LOSO $R^2$ in both scenarios. At Dingling—the regional background site 11 km from Changping and more than 30 km from the urban core—$NO_2$ predictions tracked temporal variation but overestimated the mean in both scenarios ($R^2$ = 0.01 in S1, 0.06 in S2), with mean biases of +19.7 and +19.5 $\mu g\ m^{-3}$ respectively, against an observed mean of 27.6 $\mu g\ m^{-3}$. Local differences in emissions may contribute to these biases. Huairou showed a similar bias in S1 ($R^2$ = 0.05, bias +17.9 $\mu g\ m^{-3}$), partially corrected by network information in S2 ($R^2$ = 0.44).

Figure 4 illustrates the behavior at Dingling during three weeks of January 2016 that included a severe haze episode. For $PM_{2.5}$, both the S1 and S2 models tracked the episode's rise, collapse, and rebuild; the regional nature of winter haze means that meteorology and the rest of the network carry most of the signal. For $NO_2$, the models reproduced the temporal pattern but at a level 20–40 $\mu g\ m^{-3}$ too high during clean periods—an offset that may reflect differences in nearby traffic emissions, which we did not measure.

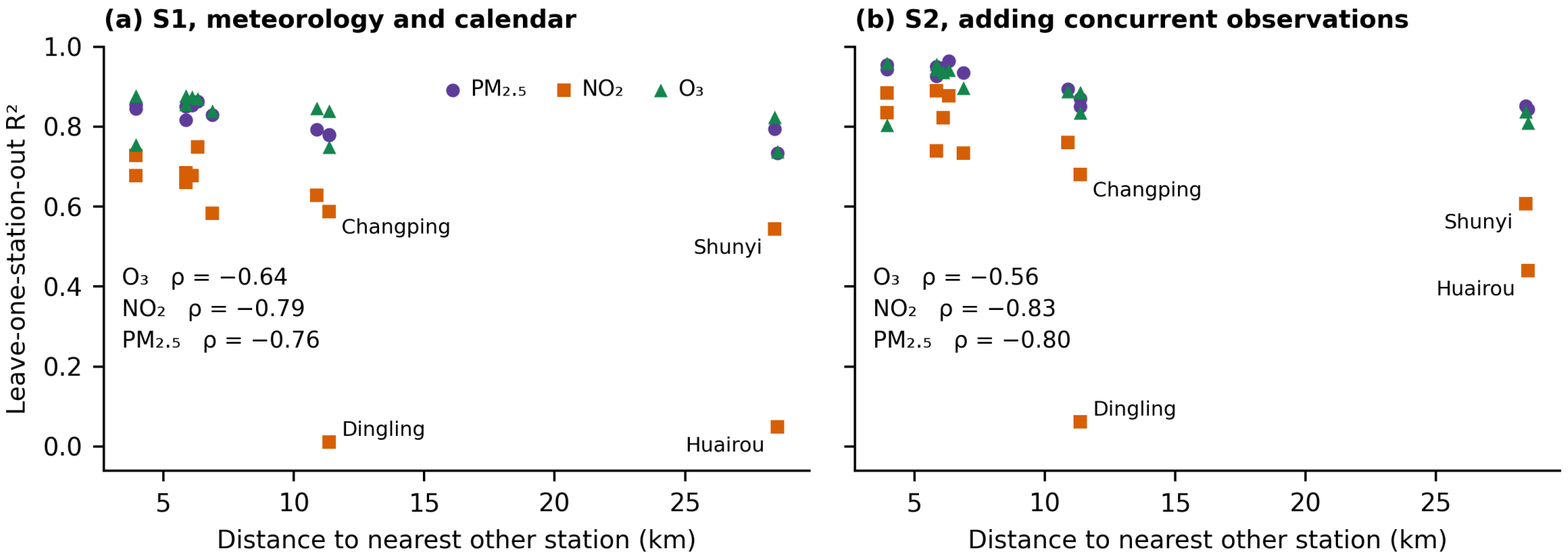

Fig. 3. Leave-one-station-out $R^2$ of LightGBM for each held-out station versus its distance to the nearest other station, (a) with meteorology-only predictors and (b) with network predictors. Labels identify four of the peripheral stations. Spearman rank correlations are shown for each pollutant.

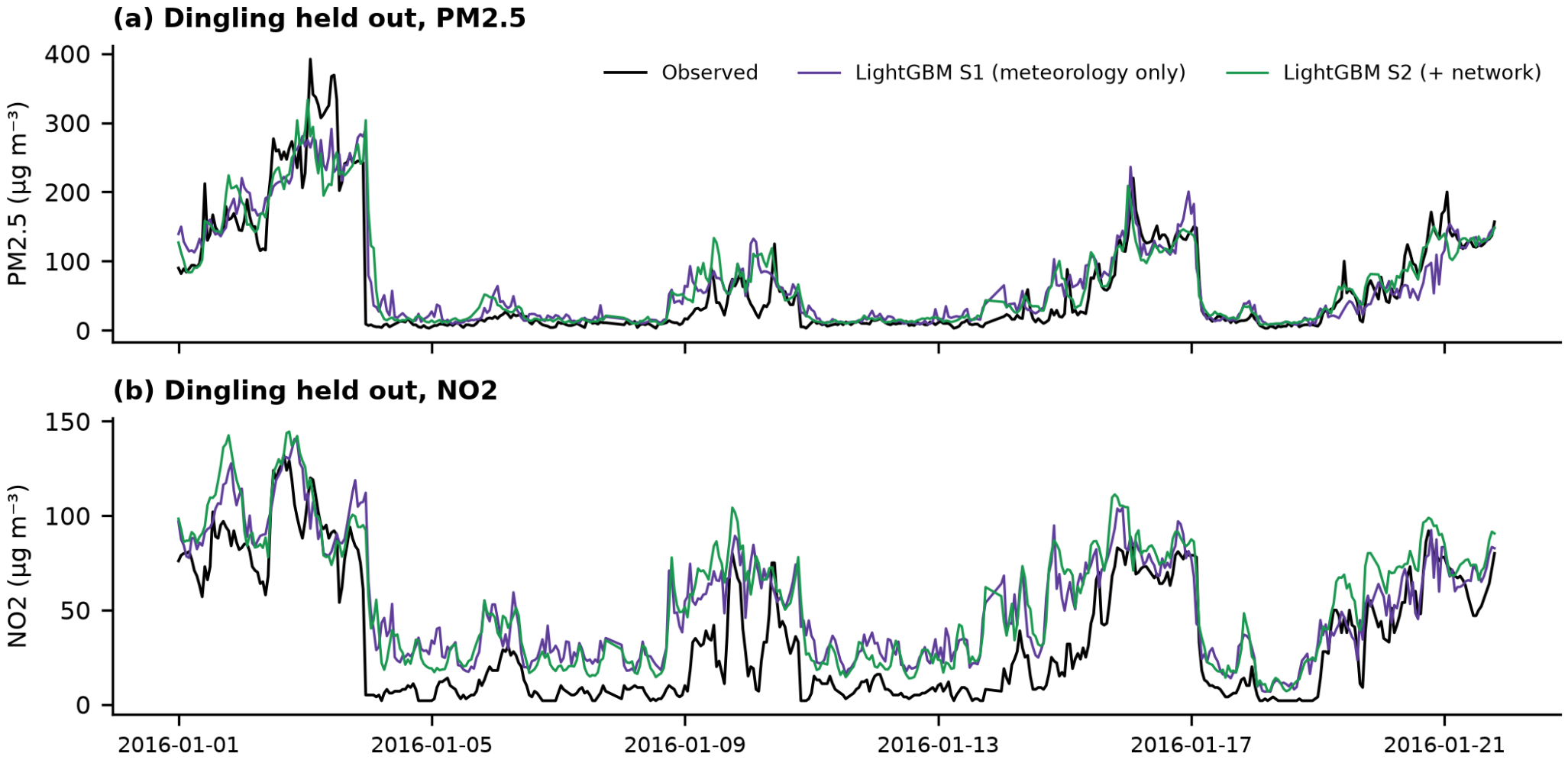

Fig. 4. Observed and leave-one-station-out predicted hourly concentrations at Dingling, 1–21 January 2016, for (a) $PM_{2.5}$ and (b) $NO_2$. Predictions are from LightGBM trained on the other 11 stations with meteorology-only (S1) and network (S2) predictors.

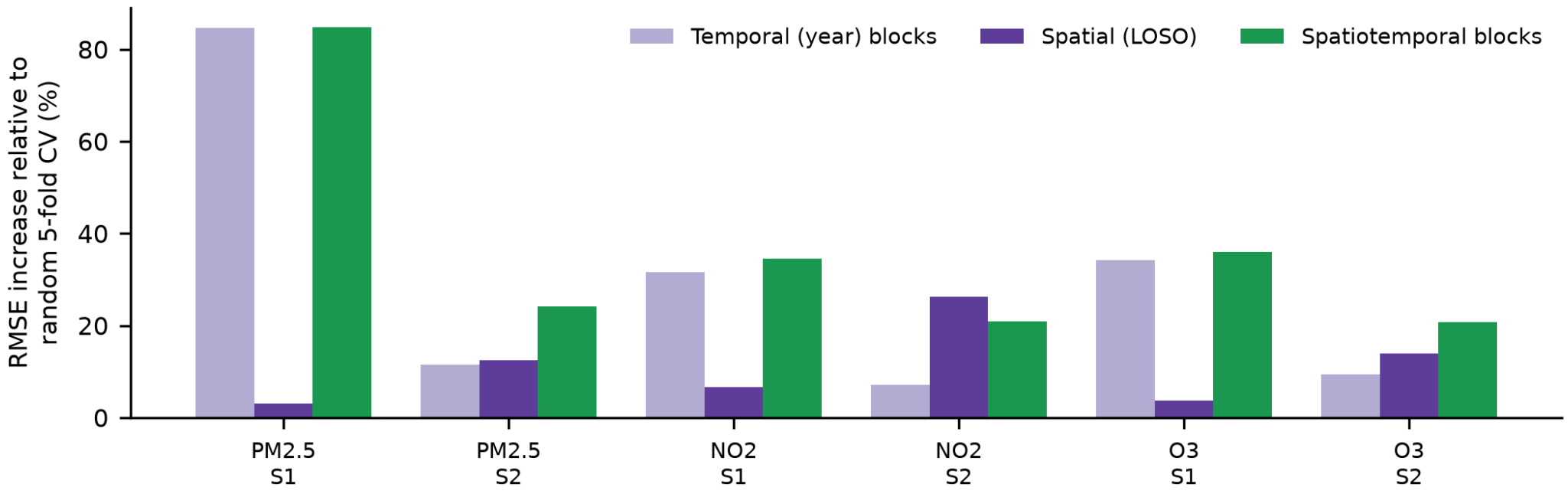

Fig. 5. Optimism of random cross-validation: percentage increase in LightGBM pooled RMSE under each blocked protocol relative to random 5-fold CV, by pollutant and predictor scenario.

# 4 Discussion

## 4.1 What the Protocols Measure

Figure 5 illustrates a general point made by Roberts et al. [7], Meyer and Pebesma [8], and Milà et al. [19]: a CV estimate is only meaningful relative to the prediction task it mimics, and the appropriate protocol is the one whose test–training relationship resembles that of the intended application. Random CV mimics gap filling at existing monitors during the monitored period, a legitimate but narrow use. Temporal blocking tests transfer across years at known sites. LOSO tests a new site at times represented in training. Spatiotemporal blocking tests a new site and an unseen period. S1 uses no pollution observations at prediction time, whereas S2 still requires other stations to report during the test period.

Wadoux et al. [20] have cautioned that spatial CV can be pessimistic when it creates extrapolation conditions that the deployment will never face. That caution applies here too: our spatiotemporal protocol halves the training set and thins the network, and we have therefore reported IDW under the same folds as a yardstick. The practical recommendation is not to replace one default with another, but to report the protocol that matches the claim, and to report a trivial baseline alongside it. A LightGBM model that scores $R^2 = 0.93$ under random CV and 0.90 under spatiotemporal CV is impressive only if IDW does not score 0.89 under the same folds—which, for $PM_{2.5}$ in Beijing, it does.

## 4.2 Implications for Urban Air-Quality Modeling

Three implications follow for smart-city applications. First, for virtual sensors and meteorological normalization that use weather and calendar predictors, the estimated spatiotemporal skill for hourly $PM_{2.5}$ in Beijing is modest ($R^2 \approx 0.42$ at an unseen station-year), and a linear model achieves almost all of it. The size of the nonlinear advantage depends on the prediction task. This echoes the finding of Kapoor and Narayanan [10] that corrected leakage frequently erases the advantage of complex models over simple ones. Second, when a live network is available, the marginal value of ML over distance weighting is a few percent of RMSE for regional pollutants and depends on what is being asked; the larger gains under random CV may reflect station-specific offsets. Covariates that encode local emission intensity—road density, land use, population—are the natural remedy for the systematic bias we found at background sites, which is precisely why land-use regression has long included them [1]. Third, errors vary by site. Across the six pollutant–scenario combinations for LightGBM, mean station

RMSE at the five sites beyond 10 km from a neighbour was 1.09–1.45 times that at the seven sites within 7 km. The positive $NO_2$ bias at Dingling warrants particular caution when estimating exposure at background sites.

### 4.3 Limitations

The analysis is limited to one city, one network of 12 stations, and four years. The spatiotemporal protocol is coarse (three station groups × four years), and finer designs such as nearest-neighbor-distance-matched CV [19] would allow the test–training distance distribution to be tuned to a specific prediction target, for example a 1-km grid. We fixed hyperparameters and used a single spatial grouping, so model rankings may vary with tuning and partitioning. Shared meteorology and temporal shifts may both affect transfer. The correlations across 12 stations are descriptive and do not isolate distance from local emissions or land use. We retained the source measurements, including 21,312 station-hours with $PM_{2.5}$ above $PM_{10}$. Their quality warrants review against instrument records.

## 5 Conclusions

For hourly $PM_{2.5}$ in this Beijing network, the advantage of LightGBM over ridge regression with weather and calendar predictors narrowed substantially when validation held out whole years. Holding out stations alone left much of that advantage intact. With live network data, gains over IDW were small for $PM_{2.5}$ and $NO_2$, and the $O_3$ ranking was sensitive to extreme observations. Station-level performance varied with distance, and both LightGBM scenarios overpredicted $NO_2$ at Dingling. Validation designs should reflect which sites, periods and concurrent measurements are available at deployment. When other stations report in real time, simple interpolation provides a useful benchmark.

**Supplementary Materials:** Fold-level results and station distances are available from the corresponding author on request.

**Author Contributions:** Conceptualization, Y.H.; methodology, Y.H. and H.H.; software, Y.H. and A.D.; validation, A.D.; formal analysis, Y.H.; data curation, A.D.; writing—original draft preparation, Y.H.; writing—review and editing, A.D., H.H. and S.Z.; visualization, Y.H.

**Funding:** This research received no external funding.

**Institutional Review Board Statement:** Not applicable.

**Informed Consent Statement:** Not applicable.

**Data Availability Statement:** The Beijing Multi-Site Air-Quality dataset is openly available from the UCI Machine Learning Repository at https://archive.ics.uci.edu/dataset/501 (CC BY 4.0). The analysis code and fold-level results are available from the corresponding author on request.

**Acknowledgments:** Perplexity Computer assisted with data-processing code and language editing. OpenAI Codex assisted with numerical checks, sensitivity analyses, figure preparation and manuscript revision.

**Conflicts of Interest:** The authors declare no conflicts of interest.